\documentclass{article}
\usepackage{microtype}
\usepackage{graphicx}
\usepackage{booktabs}
\usepackage{amsmath,amssymb,mathtools,amsthm}
\usepackage{hyperref}

\usepackage[accepted]{icml2025}
\makeatletter
\renewcommand{\Notice@String}{}
\makeatother
\hypersetup{hypertexnames=false,pdfsubject={Nambu World Model with Volume Preservation}}
\usepackage{algorithm,algorithmic}
\usepackage{multirow}
\usepackage{placeins}

\theoremstyle{plain}
\newtheorem{theorem}{Theorem}
\newtheorem{proposition}{Proposition}
\theoremstyle{remark}

\icmltitlerunning{Nambu World Model with Volume Preservation}
\newcommand{\vo}{\boldsymbol{o}}
\newcommand{\vz}{\boldsymbol{z}}
\newcommand{\vu}{\boldsymbol{u}}
\newcommand{\vf}{\boldsymbol{f}}
\newcommand{\vq}{\boldsymbol{q}}

\newcommand{\dflow}{\varPhi}
\begin{document}
\twocolumn[
\icmltitle{Nambu World Model with Volume Preservation}
\begin{icmlauthorlist}
\icmlauthor{Zhouyang Yu}{inst}
\icmlauthor{Xiangteng Zhang}{inst}
\icmlauthor{Haimingyue Zhang}{inst}
\icmlauthor{Yao Lyu}{inst}
\icmlauthor{Yang Guan}{inst}
\icmlauthor{Shengbo Eben Li}{inst}
\end{icmlauthorlist}
\icmlaffiliation{inst}{College of AI \& School of Vehicle and Mobility, Tsinghua University, Beijing, China}
\icmlcorrespondingauthor{Shengbo Eben Li}{lishbo@tsinghua.edu.cn}
\icmlkeywords{World models, Nambu dynamics, volume preservation, geometric integration}
\vskip 0.3in
]
\printAffiliationsAndNotice{}
\begin{abstract}
World models learn predictive representations of environmental dynamics, but unconstrained latent transitions can distort state distributions and accumulate errors over long horizons. We propose Nambu World Model (NWM), which explicitly incorporates multiple invariants to better constrain the learning of physical dynamics. The learned Nambu dynamics preserve latent volume, providing a structural constraint against latent volume collapse in long-horizon world-model rollouts. To retain this property under discretization, we adopt a volume-preserving Strang splitting scheme that exactly preserves latent volume at each prediction step. Experiments on an image-only planar-binary task across three seeds show that NWM combines improved long-horizon prediction accuracy, stable latent volume evolution, and robustness to moderate step-size changes.
\end{abstract}

\section{Introduction}
Large models for embodied intelligence commonly build on pretrained foundation models to acquire transferable perceptual and semantic representations for downstream reasoning and control \citep{driess2023,zitkovich2023,kim2024}. Extending these capabilities to physical interaction motivates learning predictive representations of environmental dynamics. While large language models primarily acquire knowledge through token prediction, world models (WMs) learn internal representations of environments and predict how they evolve, potentially conditioned on actions, supporting planning, decision making, and policy learning \citep{ha2018,zhang2026wac,zhang2026gemp}. WMs are thus becoming an increasingly important direction in foundation-model research, connecting broadly learned representations to physical reasoning and action through predictive knowledge of environmental dynamics \citep{assran2025}.

\begin{figure*}[!t]
\vspace*{6pt}
\centering
\includegraphics[width=0.98\textwidth]{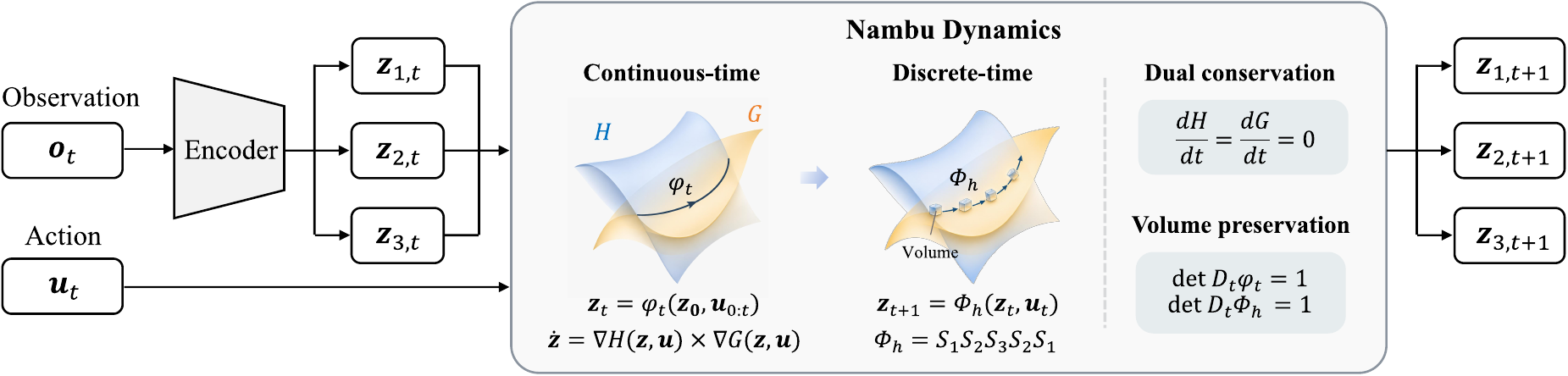}
\par\vspace{-4pt}
\caption{Overview of Nambu World Model (NWM). The encoder maps observation $\vo_t$ to three latent blocks. Conditioned on action $\vu_t$, learned invariants $H$ and $G$ define Nambu-type dynamics, with the cross product applied coordinatewise across blocks. For a fixed action, both invariants remain constant along the continuous flow, which also preserves latent volume. The discrete predictor $\dflow_h$ composes five exact shear subflows in the order $1$--$2$--$3$--$2$--$1$, with durations $h/2,h/2,h,h/2,h/2$. It preserves volume in exact arithmetic, but need not preserve either learned invariant exactly.}
\label{fig:architecture}
\vspace{-4pt}
\end{figure*}

However, conventional WMs often learn latent transitions without explicit constraints on their dynamical structure. A low prediction loss alone does not ensure informative representations or physically consistent recursive rollouts. Jointly learned encoders and predictors can admit collapsed representations unless additional mechanisms prevent them, while unconstrained transitions can contract or distort latent state distributions and accumulate errors over long prediction horizons. Training-time regularization can mitigate representation collapse \citep{bardes2022}, but does not by itself impose conservation laws or volume preservation on the transition map at inference. In physical environments, conserved quantities constrain individual trajectories, while phase-space volume characterizes the evolution of state ensembles. Encoding these structures directly into the predictor therefore offers a principled inductive bias for long-horizon world modeling.

Recent work has accordingly sought to explicitly build dynamical structure into learned predictors. Hamiltonian neural networks parameterize vector fields through a learned scalar energy function, enforcing conservation of that energy in continuous time \citep{greydanus2019}. LeHami extends this approach to visual world models through action-conditioned Hamiltonian flows and symplectic leapfrog integration \citep{yalovetzky2026}. These methods demonstrate how structural constraints can be built into latent dynamics and their numerical evolution. However, many physical systems conserve multiple quantities simultaneously, such as energy and angular momentum in an isolated two-body system. This multi-invariant structure is not explicitly captured by standard single-Hamiltonian models, which encode a single conservation law.

To address this challenge, we propose Nambu World Model (NWM), which uses two learned scalar invariants to define the continuous latent dynamics for a fixed action \citep{nambu1973}. We discretize these dynamics with an explicit, second-order Strang splitting scheme that preserves latent volume in exact arithmetic. This prevents artificial volume contraction or expansion from accumulating over successive prediction steps.

\begin{samepage}
Our contributions are threefold:
\begin{itemize}
\item \textbf{Multi-invariant latent dynamics.} We introduce a Nambu-type world model whose continuous latent dynamics preserve two learned invariants for any fixed action.
\item \textbf{Volume-preserving discrete prediction.} We use a differentiable Strang splitting scheme that updates one latent block at a time while holding the others fixed. Under the stated assumptions, it preserves latent volume, reverses updates by changing the step size from $h$ to $-h$, and achieves second-order accuracy.
\item \textbf{Improved long-horizon prediction accuracy.} On an image-only planar-binary task across three seeds, NWM achieves lower mean test error than WM and LeHami through 32-step forecasts and at all six tested step sizes.
\end{itemize}
\end{samepage}

\section{Preliminaries}
\subsection{Nambu Dynamics}
\label{sec:nambu-basic}
Nambu dynamics describe state evolution through two scalar functions whose gradients jointly determine the direction of motion. These functions serve as generators of the vector field and are invariants of the continuous dynamics \citep{nambu1973}. Compared to standard Hamiltonian formulation, which generates dynamics from a single scalar function, the Nambu construction provides a direct way to encode multiple conserved quantities in the vector field. 

In the basic three-dimensional setting, the velocity is the cross product of these gradients and is therefore tangent to the level surfaces of both invariants. Let $\vz=(z_1,z_2,z_3)\in\mathbb R^3$ be the state at time $t$, with scalar components $z_i\in\mathbb R$ for $i=1,2,3$. Let $H(\vz)$ and $G(\vz)$ be the smooth scalar functions.
The dynamics induced by $H(\vz)$ and $G(\vz)$ are
\begin{equation}
 \begin{aligned}
 \dot z_1&=\frac{\partial H}{\partial z_2}\frac{\partial G}{\partial z_3}
            -\frac{\partial H}{\partial z_3}\frac{\partial G}{\partial z_2},\\
 \dot z_2&=\frac{\partial H}{\partial z_3}\frac{\partial G}{\partial z_1}
            -\frac{\partial H}{\partial z_1}\frac{\partial G}{\partial z_3},\\
 \dot z_3&=\frac{\partial H}{\partial z_1}\frac{\partial G}{\partial z_2}
            -\frac{\partial H}{\partial z_2}\frac{\partial G}{\partial z_1},\\
 \end{aligned}
 \label{eq:nambu-dynamics}
\end{equation}

For a state comprising $d$ triplets, write $\vz=(\vz_1,\vz_2,\vz_3)\in\mathbb R^{3d}$ with $\vz_i\in\mathbb R^d$. Applying the same construction to each coordinate triplet gives the vector form \citep[Eq.~(6)]{nambu1973}
\begin{equation}
\begin{aligned}
 \dot\vz_1&=\nabla_{\vz_2}H\odot\nabla_{\vz_3}G
             -\nabla_{\vz_3}H\odot\nabla_{\vz_2}G,\\
 \dot\vz_2&=\nabla_{\vz_3}H\odot\nabla_{\vz_1}G
             -\nabla_{\vz_1}H\odot\nabla_{\vz_3}G,\\
 \dot\vz_3&=\nabla_{\vz_1}H\odot\nabla_{\vz_2}G
             -\nabla_{\vz_2}H\odot\nabla_{\vz_1}G,
\end{aligned}
\label{eq:multi-triplet}
\end{equation}
Here $\odot$ denotes elementwise multiplication, and $H(\vz)$ and $G(\vz)$ are scalar functions of the full state that may couple different blocks.

\subsection{Geometric Properties}
\label{sec:continuous-geometry}
Assume that $H$ and $G$ are twice continuously differentiable.

\paragraph{Dual conservation.}
Cross-product orthogonality within each coordinate triplet gives $dH/dt=dG/dt=0$. Thus both invariants remain constant along the continuous trajectories, including when they couple different state blocks. In physical models, they may represent energy and another invariant; in learned latent models, they need not coincide with known physical quantities.

\paragraph{Volume preservation.}
The continuous dynamics in Eq.~\eqref{eq:multi-triplet} preserve $3d$-dimensional phase-space volume, with $\det D_{\vz}\varphi_t(\vz)=1$. Here $\varphi_t$ is the exact flow map that takes an initial state $\vz$ to its state at time $t$, and $D_{\vz}\varphi_t$ is its Jacobian with respect to the initial state. Generic numerical discretizations do not necessarily preserve this property. Retaining it at discrete time steps requires a volume-preserving integrator, such as the Feng--Shang splitting method for divergence-free systems \citep{feng1995}.

\section{Method}
\label{sec:method}
NWM combines two structural properties: conservation of two learned invariants along continuous latent trajectories under a fixed action and preservation of ambient latent volume in discrete prediction. Using the multi-triplet construction introduced in Section~\ref{sec:nambu-basic}, we parameterize a latent vector field and apply an explicit Strang splitting scheme with a discrete volume guarantee. These are distinct properties: exact volume preservation does not imply exact conservation of the learned invariants in discrete time.

\subsection{State Representation}
To construct a Nambu-type predictor with two invariants, we choose three directly encoded state vectors $\vz_{i,t}\in\mathbb R^d$, with total dimension $D=3d$. This is a model design, not an assumption of statistical independence between the vectors. Given an observation $\vo_t$, a shared encoder $E_\theta$ with trainable parameters $\theta$ and three output heads produces
\begin{equation}
 \vz_t=(\vz_{1,t},\vz_{2,t},\vz_{3,t})
       =E_\theta(\vo_t),
 \label{eq:encoder}
\end{equation}
The observation $\vo_t$ can be an image clip with window length $W$, ordered causally and ending at time $t$.

\subsection{Action-Conditioned Nambu Transition Model}
\label{sec:action-conditioned}
For a fixed action $\vu$, continuous evolution of the three latent vectors is driven by two learned scalar invariants $H_w$ and $G_w$, where $w$ collects their trainable parameters. We parameterize each invariant as a sum of three scalar functions, one for each latent state vector $\vz_i$:
\begin{equation}
 \begin{aligned}
 H_w(\vz,\vu)&=\sum_{i=1}^3H_{w,i}(\vz_i,\vu),\\
 G_w(\vz,\vu)&=\sum_{i=1}^3G_{w,i}(\vz_i,\vu).
 \end{aligned}
 \label{eq:generators}
\end{equation}

Each pair $H_{w,i}$ and $G_{w,i}$ depends on the corresponding latent state vector $\vz_i$ and the action $\vu$. This separable form allows each $\vz_i$ to be updated exactly while the other two latent state vectors are held fixed, enabling explicit Strang splitting. The three state vectors remain dynamically coupled through products of gradients of these component functions. Substituting Eq.~\eqref{eq:generators} into Eq.~\eqref{eq:multi-triplet} gives
\begin{equation}
\begin{aligned}
 \dot\vz_1&=\nabla_{\vz_2}H_2\odot\nabla_{\vz_3}G_3
             -\nabla_{\vz_3}H_3\odot\nabla_{\vz_2}G_2,\\
 \dot\vz_2&=\nabla_{\vz_3}H_3\odot\nabla_{\vz_1}G_1
             -\nabla_{\vz_1}H_1\odot\nabla_{\vz_3}G_3,\\
 \dot\vz_3&=\nabla_{\vz_1}H_1\odot\nabla_{\vz_2}G_2
             -\nabla_{\vz_2}H_2\odot\nabla_{\vz_1}G_1,
\end{aligned}
\label{eq:field}
\end{equation}

Here we suppress the parameter subscript $w$ and the arguments of $H_i(\vz_i,\vu)$ and $G_i(\vz_i,\vu)$; all state derivatives hold $\vu$ fixed. Denote the right-hand sides by $\vf_1(\vz_2,\vz_3,\vu)$, $\vf_2(\vz_3,\vz_1,\vu)$, and $\vf_3(\vz_1,\vz_2,\vu)$.

\begin{proposition}[Dual conservation under a fixed action]
\label{prop:conservation}
Fix $\vu$ and assume $H(\cdot,\vu)$ and $G(\cdot,\vu)$ are twice continuously differentiable. The dynamics in Eq.~\eqref{eq:field} preserve the two invariants $H=\sum_iH_i$ and $G=\sum_iG_i$:
\begin{equation}
 \frac{dH(\vz,\vu)}{dt}=\frac{dG(\vz,\vu)}{dt}=0.
 \label{eq:continuous}
\end{equation}
\end{proposition}
\begin{proof}
With $\vu$ fixed, $H(\cdot,\vu)$ and $G(\cdot,\vu)$ have no explicit time dependence. Writing $\nabla_j=(\partial_{z_{1,j}},\partial_{z_{2,j}},\partial_{z_{3,j}})$ for differentiation within coordinate triplet $j$, where $j=1,\ldots,d$, we obtain
\[
\begin{aligned}
 \frac{dH}{dt}
 &=\sum_{j=1}^d\sum_{i=1}^3
   \frac{\partial H}{\partial z_{i,j}}f_{i,j}\\
 &=\sum_{j=1}^d\nabla_jH\cdot
   (\nabla_jH\times\nabla_jG)=0,
\end{aligned}
\]
and the same orthogonality gives $dG/dt=0$.
\end{proof}

\begin{proposition}[Continuous volume preservation under prescribed actions]
\label{prop:continuous-volume}
Assume $H$ and $G$ are twice continuously differentiable in state and action. Let $\vu(t)$ be a common externally prescribed, piecewise-continuous action schedule, independent of the initial state, with finitely many discontinuities on each finite time interval. The exact flow $\varphi_t$ of $\dot\vz=\vf(\vz,\vu(t))$ from time $0$ to $t$ preserves ambient latent volume: for every measurable set $A$ in its flow domain,
\begin{equation}
 \operatorname{Vol}\!\left(\varphi_t(A)\right)=\operatorname{Vol}(A).
 \label{eq:continuous-volume}
\end{equation}
\end{proposition}
\begin{proof}
Using the coordinate-triplet derivatives $\nabla_j$ defined above, at each fixed time $\vu(t)$ is independent of $\vz$, so equality of mixed state partial derivatives gives
\[
 \nabla_{\vz}\cdot\vf
 =\sum_{j=1}^d\nabla_j\cdot(\nabla_jH\times\nabla_jG)=0.
\]
For continuous actions, applying Liouville's formula \citep{teschl2012} to the variational equation of the flow yields
\[
\begin{aligned}
 \det D_{\vz}\varphi_t(\vz)
 &=\exp\!\left(\int_0^t \nabla_{\vz}\cdot\vf\bigl(\varphi_\tau(\vz),\vu(\tau)\bigr)\,d\tau\right)\\
 &=1.
\end{aligned}
\]
For piecewise-continuous actions, the same identity follows by composing the flows between switches, since the state remains continuous and the unit Jacobian determinants multiply. Finally, the flow is a diffeomorphism onto its image, and the change-of-variables formula gives, for every measurable set $A$ in its domain,
\[
\begin{aligned}
 \operatorname{Vol}\!\left(\varphi_t(A)\right)
 &=\int_A\left|\det D_{\vz}\varphi_t(\vz)\right|\,d\vz\\
 &=\int_A 1\,d\vz=\operatorname{Vol}(A).
\end{aligned}
\]
Intermediate steps for the divergence and determinant identities appear in Appendix~\ref{app:continuous-volume}.
\end{proof}

The two conclusions have different scopes. For differentiable prescribed actions, $dH(\vz(t),\vu(t))/dt=\nabla_{\vu}H\cdot\dot\vu$, and likewise for $G$, so their values are generally not conserved. For piecewise-constant actions, conservation holds within each constant-action interval but generally not across switches. Volume preservation holds for the full prescribed schedule.

\subsection{Volume-Preserving Discretization}
\label{sec:integration}
The exact flow of the Nambu-type dynamics preserves ambient latent volume under a common prescribed action schedule, as established in Proposition~\ref{prop:continuous-volume}. This property prevents the dynamics from contracting or expanding the volume occupied by latent state ensembles. However, a generic numerical discretization can destroy this property, introducing artificial volume contraction or expansion during recursive prediction. 

Retaining this geometric constraint in the discrete predictor therefore requires a volume-preserving discretization. Such methods include the Feng--Shang splitting method for divergence-free systems \citep{feng1995}, generating-function difference schemes \citep{shang1994}, and structure-preserving Nambu splitting \citep{horikoshi2024}. We apply second-order Strang splitting \citep{strang1968} to three exactly solvable shear subflows. Each subflow preserves latent volume, so their composition yields an explicit, volume-preserving Strang splitting scheme. For one transition of duration $h$, fix $\vu_t$. Since each $\vf_i$ is independent of its own block, that block can be advanced exactly while the others are fixed. Starting from $\vz_t=(\vz_{1,t},\vz_{2,t},\vz_{3,t})$, execute five updates in order:
\begin{equation}
\begin{aligned}
 \vz_{1,t+1/2}&=\vz_{1,t}+\tfrac h2\vf_1(\vz_{2,t},\vz_{3,t},\vu_t),\\
 \vz_{2,t+1/2}&=\vz_{2,t}+\tfrac h2\vf_2(\vz_{3,t},\vz_{1,t+1/2},\vu_t),\\
 \vz_{3,t+1}&=\vz_{3,t}+h\vf_3(\vz_{1,t+1/2},\vz_{2,t+1/2},\vu_t),\\
 \vz_{2,t+1}&=\vz_{2,t+1/2}+\tfrac h2\vf_2(\vz_{3,t+1},\vz_{1,t+1/2},\vu_t),\\
 \vz_{1,t+1}&=\vz_{1,t+1/2}+\tfrac h2\vf_1(\vz_{2,t+1},\vz_{3,t+1},\vu_t).
\end{aligned}
\label{eq:split}
\end{equation}

The subscript $t+1/2$ labels an intermediate split-stage value, not a common physical midpoint for all blocks. The process advances half steps in forward and reverse order without implicit solves. Define $\dflow_h(\vz_t,\vu_t):=\vz_{t+1}$, where $\vz_{t+1}=(\vz_{1,t+1},\vz_{2,t+1},\vz_{3,t+1})$ is the result of these five updates.

\begin{theorem}[Discrete geometry]
\label{thm:geometry}
Let the component functions $H_{w,i}$ and $G_{w,i}$ be twice continuously differentiable on their Euclidean input spaces. For fixed $\vu$ and any real $h$, Eq.~\eqref{eq:split} defines a globally invertible, continuously differentiable map with a continuously differentiable inverse satisfying, in exact arithmetic,
\begin{equation}
 \det D_{\vz}\dflow_h=1,\qquad \dflow_h^{-1}=\dflow_{-h}.
 \label{eq:guarantee}
\end{equation}

\end{theorem}
\begin{proof}
Fix $\vu$. Denote the five successive updates in Eq.~\eqref{eq:split} by $S_1^{h/2}$, $S_2^{h/2}$, $S_3^h$, $S_2^{h/2}$, and $S_1^{h/2}$, respectively. Here $S_i^\tau$ updates block $i$ with step size $\tau$, leaving the other two blocks unchanged. We denote these remaining blocks collectively by $\vz_{\neg i}$. In the ordering $(\vz_i,\vz_{\neg i})$, its Jacobian is
\begin{equation}
 DS_i^\tau=
 \begin{pmatrix}I_d&\tau D_{\vz_{\neg i}}\vf_i\\0&I_{2d}\end{pmatrix},
 \qquad \det DS_i^\tau=1.
\end{equation}
The unchanged blocks determine the increment, so subtraction gives the global inverse $(S_i^\tau)^{-1}=S_i^{-\tau}$. The assumed smoothness makes both maps continuously differentiable. Equation~\eqref{eq:split} is the composition
\begin{equation}
 \dflow_h=S_1^{h/2}\circ S_2^{h/2}\circ S_3^h
             \circ S_2^{h/2}\circ S_1^{h/2}.
\end{equation}
By the chain rule its determinant is the product of five unit determinants, evaluated at the successive intermediate states. Reversing the composition and negating each stage duration gives $\dflow_{-h}$ because the stage sequence is palindromic. Thus the predictor is a global diffeomorphism with unit determinant; change of variables proves preservation of measurable-set volume. For any common externally prescribed action sequence, the multi-step composition also preserves volume, since its Jacobian determinant is a product of unit determinants.
\end{proof}

\begin{theorem}[Second-order accuracy]
\label{thm:accuracy}
Fix $\vu$. If the vector field in Eq.~\eqref{eq:field} is twice continuously differentiable with bounded derivatives on a neighborhood containing the exact and numerical trajectories over a fixed finite interval, the method in Eq.~\eqref{eq:split} has local error $O(h^3)$ and global error $O(h^2)$ relative to the exact flow of that vector field, starting from the same initial state.
\end{theorem}
The proof is given in Appendix~\ref{app:accuracy}. 

\begin{figure*}[t]
\centering
\includegraphics[width=0.98\textwidth]{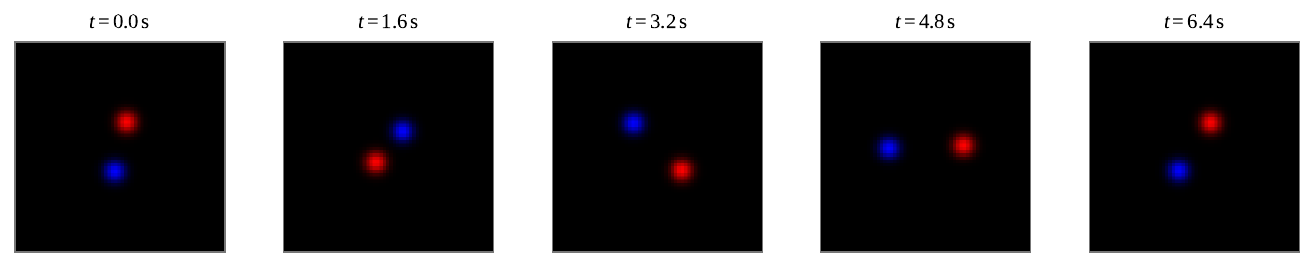}
\caption{Time slices from the first planar-binary validation trajectory. Red and blue identify the two equal-mass bodies.}
\label{fig:binary-slices}
\end{figure*}

\subsection{Learning Objective}
For a visual training segment, let $\boldsymbol\Theta=(\theta,w)$ collect the encoder parameters and the parameters of the learned invariants, and let $\dflow_{h,w}^{(r)}(\vz_t,\vu_{t:t+r-1})$ denote the $r$-fold action-conditioned composition of the discrete flow. The prediction objective is
\begin{equation}
 \mathcal L(\boldsymbol\Theta)
   =\frac{1}{K}\sum_{r=1}^K\Big\|
     \dflow_{h,w}^{(r)}\!\left(E_\theta(\vo_t),\vu_{t:t+r-1}\right)-E_\theta(\vo_{t+r})\Big\|_2^2.
 \label{eq:loss}
\end{equation}
Here $K$ is the rollout horizon. Each summand compares the $r$-step latent prediction with the encoding of the corresponding future observation. Applying the chain rule gives the parameter gradients
\begin{equation}
 \begin{aligned}
 \nabla_\theta\mathcal L
   &=\frac{2}{K}\sum_{r=1}^K
       \Big[\big(D_{\vz}\dflow_{h,w}^{(r)}\big)
       D_\theta E_\theta(\vo_t)-D_\theta E_\theta(\vo_{t+r})\Big]^{\!\top}\\
   &\quad\cdot\Big[\dflow_{h,w}^{(r)}\!\left(E_\theta(\vo_t),\vu_{t:t+r-1}\right)
       -E_\theta(\vo_{t+r})\Big],\\
 \nabla_w\mathcal L
   &=\frac{2}{K}\sum_{r=1}^K
       \big(D_w\dflow_{h,w}^{(r)}\big)^{\!\top}\\
   &\quad\cdot\Big[\dflow_{h,w}^{(r)}\!\left(E_\theta(\vo_t),\vu_{t:t+r-1}\right)
       -E_\theta(\vo_{t+r})\Big].
 \end{aligned}
 \label{eq:loss-gradients}
\end{equation}

Derivatives of $\dflow_{h,w}^{(r)}$ in Eq.~\eqref{eq:loss-gradients} are evaluated at $(E_\theta(\vo_t),\vu_{t:t+r-1})$. Gradients update the encoder through both prediction and target branches, and the parameters of the learned invariants through the composed transitions.

Because both branches depend on the learned encoder, a representation regularizer can optionally be added to Eq.~\eqref{eq:loss} to constrain the latent distribution, for example as $\lambda(K+1)^{-1}\sum_{r=0}^K\mathcal R(\vz_{t+r})$. Here $\lambda\geq0$ balances prediction and regularization; the prediction coefficient is one. The regularizer $\mathcal R$ may be SIGReg \citep{balestriero2025}; it acts jointly on the three blocks across batch samples at each time offset, including the initial encoding.

\section{Experiments}
\label{sec:experiments}

\begin{figure*}[t]
\centering
\includegraphics[width=\textwidth]{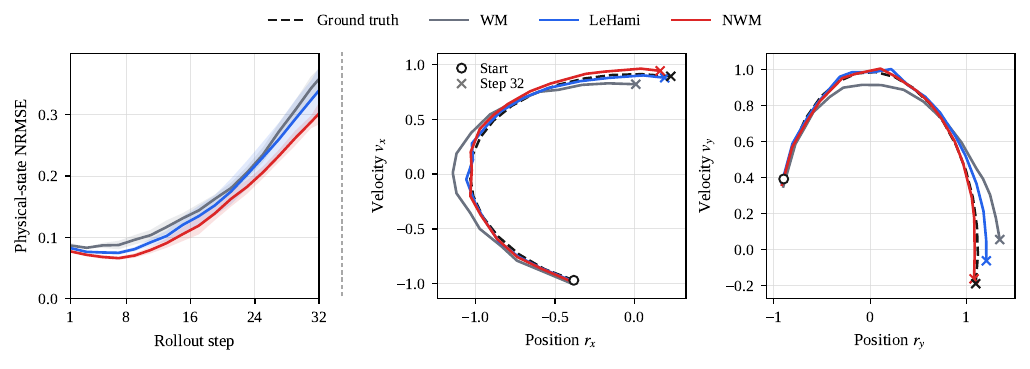}
\caption{Test-set physical-state predictions from the frozen 25-NN probe over 32 autonomous steps. Left: mean NRMSE across three seeds. Center and right: phase portraits in $(r_x,v_x)$ and $(r_y,v_y)$, comparing predictions with ground truth; markers identify the start and step 32.}
\label{fig:visual-probe-32}
\end{figure*}

\subsection{Experimental Setup}
\paragraph{Task.}
We study an uncontrolled equal-mass planar binary in nondimensional relative coordinates $(r_x,r_y,v_x,v_y)$. Its dynamics are $\dot{\boldsymbol r}=\boldsymbol v$ and $\dot{\boldsymbol v}=-\boldsymbol r/\|\boldsymbol r\|^3$. The system has multiple conserved quantities, including the specific energy $E=\frac12\|\boldsymbol v\|^2-1/\|\boldsymbol r\|$ and angular momentum $L=r_xv_y-r_yv_x$. Each frame is a single-view $64\times64$ RGB image: the two bodies occupy the red and blue channels and their center of mass remains at the image center. Figure~\ref{fig:binary-slices} shows fixed time slices from the first validation trajectory. The dataset contains 300 trajectories of 80 frames sampled at $h=0.1\,\mathrm{s}$. We use 210 trajectories for training, 45 for validation, and 45 for testing.

\paragraph{Baselines.}
We compare two typical world-model baselines. \emph{WM} directly fits a neural latent vector field using an explicit Euler update. The predictor has no built-in constraint on conserved quantities or latent volume. \emph{LeHami} \citep{yalovetzky2026} instead adopts Hamiltonian dynamics on coordinate--momentum channels, using a single learned separable Hamiltonian with kinetic and potential terms. Prediction uses the leapfrog integrator, alternating half-step momentum updates with a full-step coordinate update. This integrator is symplectic and volume preserving in exact arithmetic, but does not generally conserve the learned Hamiltonian exactly at finite step size. LeHami uses one learned Hamiltonian, whereas NWM uses two learned invariants to define its continuous dynamics.

\paragraph{Encoder architecture.}
All methods take a causal window of four RGB image frames as the observation and map it to a 60-dimensional latent state. They use the same convolutional backbone design and SG-based state construction, with equal encoder parameter counts. Here SG denotes Savitzky--Golay estimation of the first time derivative from a sequence of frame encodings \citep{savitzky1964}. WM and LeHami use the same encoder and state construction $\vz=[\vq,\boldsymbol p]$, with $\vq,\boldsymbol p\in\mathbb R^{30}$. A frame encoder produces the position features $\vq$, and SG constructs the momentum features $\boldsymbol p=\operatorname{SG}(\vq)$. LeHami assigns these channels explicit position and momentum roles in its Hamiltonian formulation, whereas WM applies an unconstrained vector field to the full state. In NWM, the three blocks $\vz_i\in\mathbb R^{20}$, $i=1,2,3$, play equivalent roles in the Nambu formulation and have no predefined physical meaning. To facilitate learning, we introduce a position--momentum interpretation within each block by partitioning it as $\vz_i=[\vz_{i,0},\vz_{i,1}]$, where $\vz_{i,0},\vz_{i,1}\in\mathbb R^{10}$ and the second subscript denotes temporal derivative order. The zeroth-order feature $\vz_{i,0}$ is encoded from images and serves as the position component. Its estimated first time derivative $\vz_{i,1}=\operatorname{SG}(\vz_{i,0})$ serves as the momentum component. This internal structure provides a physical inductive bias without assigning distinct physical roles to the three Nambu blocks. See Appendix~\ref{app:architecture} for network architecture details.

\paragraph{Training.}
All three methods are trained with a prediction loss and a representation regularizer. The prediction loss is the mean squared error in latent space between an eight-step rollout and the encodings of the corresponding eight future frames. All methods apply SIGReg only to the position channels: $\vq$ for WM and LeHami, and $\vz_{i,0}$ for NWM. Each model is trained with RADAR \citep{ren2026radar} for 100 epochs, batch size 32, a learning rate of $3\times10^{-4}$, and three seeds (0, 1, and 2).

\paragraph{Evaluation.}
We use normalized root mean square error (NRMSE) in physical state space for both validation and testing. A frozen 25-nearest-neighbor probe maps each predicted latent state to a physical state by averaging the labels of its nearest training encodings. The probe indexes every fourth training encoding and computes distances after standardizing latent coordinates using training-set statistics. At prediction step $k$, NRMSE is
\begin{equation}
e_k=\sqrt{\frac{1}{4N}\sum_{n=1}^{N}\sum_{j=1}^{4}
\left(\frac{\widehat s_{n,k,j}-s_{n,k,j}}{\sigma_j}\right)^2}.
\label{eq:visual-probe-nrmse}
\end{equation}
Here $N$ is the number of evaluated trajectories, $\widehat s_{n,k,j}$ and $s_{n,k,j}$ are the predicted and true values of component $j$ of $(r_x,r_y,v_x,v_y)$, and $\sigma_j$ is that component's training-set standard deviation. Lower NRMSE indicates more accurate predictions.
For each method and seed, we select the checkpoint with the lowest mean validation NRMSE and use it for all test evaluations.

\subsection{Prediction Performance}

At the reference step size $h=0.1$, Figure~\ref{fig:visual-probe-32} compares autonomous prediction errors and phase-space projections over 32 steps. 
At step 32, NWM achieves a mean NRMSE of 0.302, compared with 0.340 for LeHami and 0.358 for WM. These values correspond to reductions of 11.2\% relative to LeHami and 15.6\% relative to WM. Training and checkpoint selection both use only the first eight prediction steps. The endpoint comparison thus evaluates the models at four times this horizon, after 24 additional steps during which each predictor evolves from its own latent predictions without access to new images.

\subsection{Step-Size Sensitivity}
\label{sec:step-size}
\begin{figure*}[t]
\centering
\includegraphics[width=\textwidth]{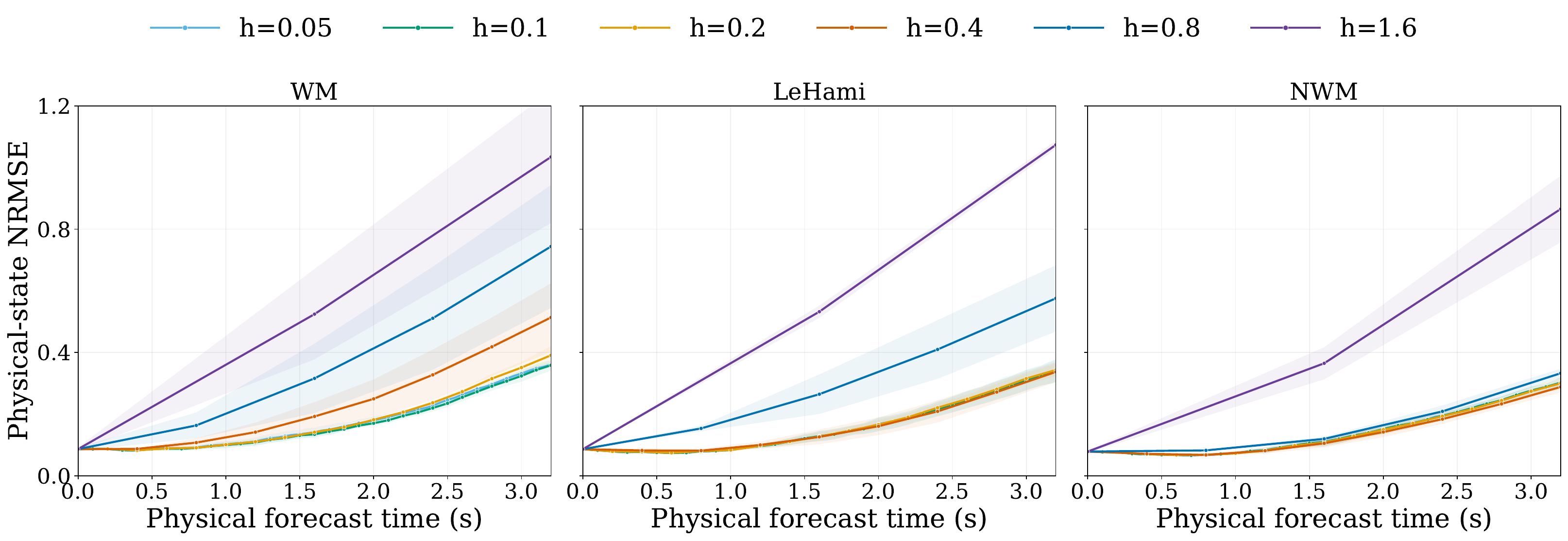}
\caption{Test-set physical-state NRMSE versus forecast time for WM, LeHami, and NWM at six integration step sizes, through $T=3.2$ s. Table~\ref{tab:step-size} summarizes errors at the two shared times $t=1.6,3.2$ s. For each method and seed, the rank-1 checkpoint selected on validation steps 1--8 is fixed across all step sizes.}
\label{fig:step-size}
\end{figure*}

All three methods are trained with the same step size $h=0.1$; at inference we vary the integration step over $h\in\{0.05,0.1,0.2,0.4,0.8,1.6\}$, without retraining. We fix the physical forecast horizon at $T=3.2$ s and compare NRMSE at the common times $t=1.6,3.2$ s. Table~\ref{tab:step-size} summarizes the error averaged over the two times and three seeds, and Figure~\ref{fig:step-size} shows the corresponding forecast-time curves.

\begin{table*}[t]
\caption{Test-set step-size sensitivity through $T=3.2$ s. NRMSE is averaged over $t=1.6,3.2$ s; cells report the three-seed mean $\pm$ sample standard deviation, rounded to two decimals. For each method and seed, the rank-1 checkpoint selected on validation steps 1--8 is fixed across all step sizes; test trajectories are not used for selection. Lower is better; bold indicates the lowest mean. A displayed standard deviation of $0.00$ is due to rounding.}
\label{tab:step-size}
\centering
\footnotesize
\setlength{\tabcolsep}{6pt}
\renewcommand{\arraystretch}{1.25}
\begin{tabular}{lcccccc}
\toprule
Method & $h=0.05$ & $h=0.1$ & $h=0.2$ & $h=0.4$ & $h=0.8$ & $h=1.6$ \\
\midrule
WM & $0.25 \pm 0.00$ & $0.25 \pm 0.01$ & $0.27 \pm 0.01$ & $0.35 \pm 0.08$ & $0.53 \pm 0.16$ & $0.78 \pm 0.18$ \\
LeHami & $0.24 \pm 0.02$ & $0.23 \pm 0.03$ & $0.24 \pm 0.01$ & $0.23 \pm 0.03$ & $0.42 \pm 0.09$ & $0.80 \pm 0.02$ \\
NWM & $\mathbf{0.21 \pm 0.02}$ & $\mathbf{0.21 \pm 0.02}$ & $\mathbf{0.20 \pm 0.02}$ & $\mathbf{0.20 \pm 0.02}$ & $\mathbf{0.23 \pm 0.01}$ & $\mathbf{0.62 \pm 0.08}$ \\
\bottomrule
\end{tabular}
\end{table*}

At the reference step size, the two-time average for NWM is 0.206. This value includes the earlier forecast at $t=1.6$ s, whereas the endpoint error of 0.302 in Figure~\ref{fig:visual-probe-32} measures accuracy at $t=3.2$ s alone.

NWM achieves the lowest mean NRMSE at all six tested step sizes. Over $h=0.05$--$0.4$, its mean error ranges from 0.197 to 0.206, remaining close to the reference-step value of 0.206. Its advantage persists at coarser steps: at $h=0.8$, NWM's error is 0.226, compared with 0.420 for LeHami and 0.530 for WM, reductions of approximately 46.2\% and 57.4\%. At $h=1.6$, NWM's error rises to 0.615, but remains below LeHami's 0.803 and WM's 0.779, reductions of approximately 23.4\% and 21.1\%. Doubling the step size from $0.8$ to $1.6$ cuts the rollout from four updates to two but more than doubles NWM's mean error. The largest tested step therefore carries a substantial accuracy cost even for NWM. 

Overall, NWM is less sensitive to coarser inference steps than LeHami and WM. The two learned invariants constrain the continuous latent dynamics and may contribute to this robustness. NWM also has more flexibility than LeHami in modeling position--momentum couplings, since the evolution of each latent block can depend jointly on position and momentum features from the other blocks. In practice, this robustness allows NWM to reach the same forecast horizon with fewer discrete integration updates at similar prediction error. For example, at $T=3.2$ s, increasing $h$ from $0.1$ to $0.4$ reduces the number of integration updates from 32 to 8 (a 75\% reduction), with mean test NRMSE remaining close to its reference-step value.

\subsection{Latent Volume Evolution}
\label{sec:latent-volume}
Theorem~\ref{thm:geometry} shows that each NWM step preserves latent volume. To compare how local volume evolves across the three predictors, we accumulate the log absolute Jacobian determinants along each autonomous rollout $\vz_{r+1}=\dflow_h(\vz_r)$:
\begin{equation}
 \ell_k=\sum_{r=0}^{k-1}\log\left|\det D_{\vz}\dflow_h(\vz_r)\right|.
 \label{eq:latent-log-volume}
\end{equation}
By the chain rule, $\ell_k$ measures the cumulative log-volume change from step zero to step $k$. A volume-preserving predictor keeps $\ell_k$ at zero throughout the rollout.

\begin{figure}[!htb]
\centering
\includegraphics[width=\columnwidth]{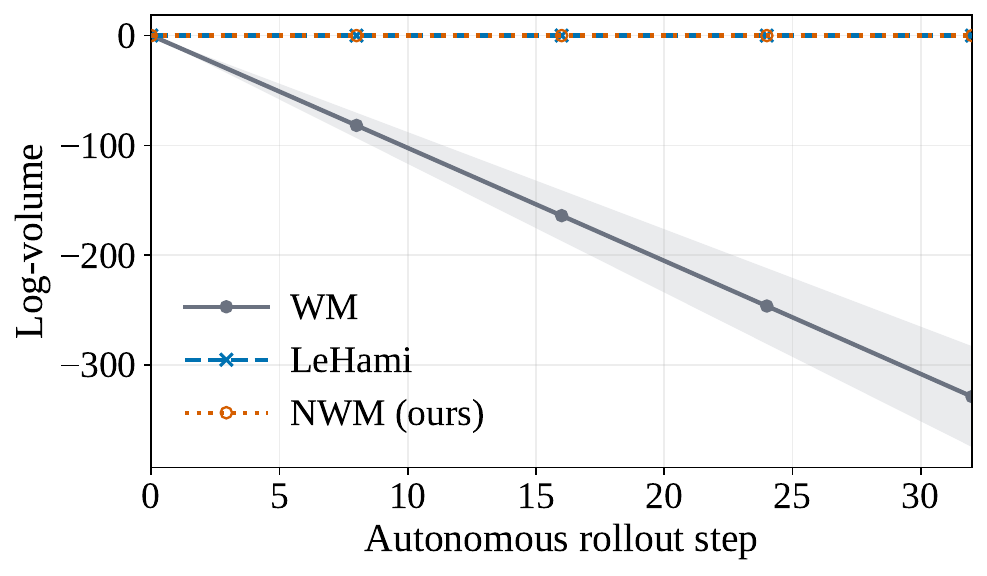}
\caption{Cumulative latent log-volume change over 32 autonomous steps on the planar-binary task (Eq.~\eqref{eq:latent-log-volume}). Curves show three-seed means and shading indicates one sample standard deviation. WM exhibits a sustained decrease, whereas the LeHami and NWM curves remain close to zero and overlap at the displayed scale.}
\label{fig:binary-latent-volume}
\end{figure}

Figure~\ref{fig:binary-latent-volume} shows the cumulative latent log-volume change over 32 autonomous prediction steps for all three methods.
For WM, the cumulative log-volume change becomes increasingly negative, indicating sustained contraction. The NWM and LeHami curves overlap near zero, as expected from the volume-preserving Strang splitting in NWM and leapfrog integration in LeHami.

\section{Related Work}
\label{sec:related}
\paragraph{Constrained World Models.}
Visual world models encode observations into latent states and predict how these states evolve \citep{ha2018,assran2025}. Both the encoder and the predictor can incorporate constraints \citep{zhang2026identifiability}.
\emph{Representation constraints} shape the distribution of encoded observations. For example, VICReg discourages collapse by maintaining variation across samples and reducing redundancy across features \citep{bardes2022}, while LeJEPA uses SIGReg to encourage an isotropic Gaussian distribution \citep{balestriero2025}.
\emph{Dynamics constraints} govern how latent states evolve during a rollout. Hamiltonian neural networks derive the vector field from a learned energy function \citep{greydanus2019}. LeHami brings this principle to visual world models through an action-conditioned Hamiltonian and a symplectic leapfrog update \citep{yalovetzky2026}. NWM combines representation regularization with a latent vector field generated by two learned invariants. For each fixed action, the continuous flow follows the intersection of their level sets.

\paragraph{Volume-Preserving Integration.}
Classical methods for integrating divergence-free vector fields include splitting into simpler volume-preserving flows \citep{feng1995} and constructing discrete maps from generating functions \citep{shang1994}. To learn dynamics from trajectories, VPNets compose volume-preserving modules \citep{zhu2022}, while locally symplectic networks exploit symplectic structure in subsets of the state coordinates \citep{bajars2023}. For Nambu systems, \citet{horikoshi2024} studies shadow Hamiltonians associated with structure-preserving splitting schemes.

\paragraph{Learning Nambu Dynamics.}
Nambu mechanics describes motion generated jointly by multiple conserved quantities \citep{nambu1973,takhtajan1994}. The Neural Nambu Tensor (NNT) of \citet{dhesi2026nnt} learns the Nambu--Poisson structure underlying an observed physical system. Given physical states and velocities, NNT fits the vector field by learning a transformation to canonical coordinates and the Hamiltonians that generate the flow. In NWM, the physical state is unobserved. The model must learn from video which features of a scene to represent and how they evolve. We use Nambu-type dynamics as an inductive bias for both tasks. The multi-step prediction loss updates the generators and the visual encoder jointly, encouraging the encoder to retain features whose evolution the constrained dynamics can predict over long horizons.

\section{Conclusion}
We introduced Nambu World Model (NWM), whose continuous latent dynamics conserve two learned invariants under fixed actions. To preserve latent volume during discrete prediction, we decompose the dynamics into exactly solvable shear flows and compose them using Strang splitting. Each shear preserves volume, so the resulting second-order predictor retains this property over the entire rollout in exact arithmetic. On the image-only planar-binary task, NWM achieved lower long-horizon prediction error than WM and LeHami while maintaining stable latent volume throughout autonomous rollouts. This advantage persisted well beyond the training horizon. NWM was also robust to moderate changes in the inference step size. In particular, increasing the step size allowed the model to reach the same forecast horizon with fewer updates and little loss of accuracy, without retraining.

Our experiments cover a single uncontrolled planar-binary system. Whether the prediction advantage persists in higher-dimensional systems or under changing actions remains an open question. The current formulation uses two learned invariants and is tailored to conservative dynamics. Future work will explore how to incorporate additional conserved quantities into the latent dynamics and extend NWM to dissipative systems, where local volume contraction can reflect physical dissipation.

\raggedbottom
\nocite{guan2026enhanced,guan2021direct}
\bibliography{references}
\bibliographystyle{icml2025}
\clearpage
\appendix
\section{Complete proofs}
\label{app:proof}

\subsection{Details of Continuous Volume Preservation}
\label{app:continuous-volume}
For Proposition~\ref{prop:continuous-volume}, the zero-divergence calculation expands as
\[
\begin{aligned}
 \nabla_{\vz}\cdot\vf
 &=\sum_{j=1}^d\nabla_j\cdot
   (\nabla_jH\times\nabla_jG)\\
 &=\sum_{j=1}^d\nabla_jG\cdot(\nabla_j\times\nabla_jH)\\
 &\quad-\sum_{j=1}^d\nabla_jH\cdot(\nabla_j\times\nabla_jG)=0,
\end{aligned}
\]
where both curls vanish by equality of mixed second derivatives. Differentiating the flow equation with respect to the initial state gives the variational equation
\[
 \frac{d}{dt}D_{\vz}\varphi_t(\vz)
 =D_{\vz}\vf(\varphi_t(\vz),\vu(t))\,D_{\vz}\varphi_t(\vz).
\]
Liouville's formula \citep{teschl2012} then gives
\[
\begin{gathered}
 \frac{d}{dt}\det D_{\vz}\varphi_t(\vz)\\
 =\operatorname{tr}\!\left(D_{\vz}\vf(\varphi_t(\vz),\vu(t))\right)
   \det D_{\vz}\varphi_t(\vz)\\
 =\bigl(\nabla_{\vz}\cdot\vf\bigr)(\varphi_t(\vz),\vu(t))
   \det D_{\vz}\varphi_t(\vz)=0.
\end{gathered}
\]
Since the initial determinant is one, it remains one. For piecewise-continuous actions, these equations hold between switches; continuity of the state and composition of the interval flows preserve the unit determinant across switches. Uniqueness of solutions and the nonsingular flow derivative make the flow a diffeomorphism onto its image, so the change-of-variables formula in the main proof applies.

\subsection{Second-Order Accuracy}
\label{app:accuracy}
\begin{proof}[Proof of Theorem~\ref{thm:accuracy}]
Fix the action $\vu$ and suppress it in the notation. Let $\boldsymbol F_i$ be the vector field with $\vf_i$ in block $i$ and zeros elsewhere, so $\vf=\sum_{i=1}^3\boldsymbol F_i$. Since $\vf_i$ is independent of $\vz_i$, each shear satisfies
\[
 S_i^\tau(\vz)=\vz+\tau\boldsymbol F_i(\vz),
 \qquad D_{\vz}\boldsymbol F_i\,\boldsymbol F_i=0.
\]
Each block advances by a total step size $h$, so the first-order increments sum to $h\vf(\vz)$. At second order, an earlier update of block $j$ changes the field used in a later update of block $i$. Taylor expansion about $\vz$ gives a contribution of $D_{\vz}\boldsymbol F_i(\vz)\boldsymbol F_j(\vz)$ multiplied by the product of the two step sizes.

For distinct blocks $i$ and $j$, these products sum to $h^2$ over both orderings. Reversing the symmetric sequence in Eq.~\eqref{eq:split} pairs each ordering with the opposite ordering at the same weight. Thus each ordering contributes $h^2/2$. Terms with $i=j$ vanish, so, evaluating all fields and derivatives at $\vz$, we obtain
\begin{equation}
\begin{aligned}
 \dflow_h(\vz)
 &=\vz+h\vf+\tfrac{h^2}{2}\sum_{i\ne j}
 D_{\vz}\boldsymbol F_i\,\boldsymbol F_j+O(h^3)\\
 &=\vz+h\vf+\tfrac{h^2}{2}D_{\vz}\vf\,\vf+O(h^3).
\end{aligned}
\end{equation}
The exact flow has the same expansion. Bounded second derivatives on the assumed trajectory neighborhood make the remainder uniform, so the local error is at most $C|h|^3$.

For $h>0$, the derivative of each shear is $I+O(h)$ on that neighborhood. By the chain rule, the one-step map has Lipschitz constant at most $1+Lh$ for some $L\ge 0$ independent of sufficiently small $h$. With global error $e_n=\|\vz_n-\varphi_{nh}(\vz_0)\|$ and a common initial state,
\[
 e_{n+1}\le(1+Lh)e_n+Ch^3,\qquad e_0=0.
\]
Let $T_{\rm end}$ be the final time. For $L>0$, iterating up to $nh\le T_{\rm end}$ gives
\[
 e_n\le Ch^3\sum_{j=0}^{n-1}(1+Lh)^j
 \le \frac{C}{L}(e^{LT_{\rm end}}-1)h^2.
\]
For $L=0$ the bound is $CT_{\rm end}h^2$. This proves second-order global accuracy on a fixed finite interval. The same argument applies in reverse time and on each constant-action interval of a fixed finite schedule when step boundaries coincide with action jumps.
\end{proof}

\section{Network architectures}
\label{app:architecture}

\subsection{Encoder Architecture}
\label{app:encoder}
All models use the per-frame backbone in Table~\ref{tab:encoder-backbone} and SG-based state construction, with 776,286 encoder parameters each. Each convolution uses a $3\times3$ kernel and is followed by batch normalization (BN) and GELU. The final linear layer also uses BN and GELU.

\begin{table}[!ht]
\centering
\caption{Shared image backbone. Shapes are channels $\times$ height $\times$ width.}
\label{tab:encoder-backbone}
\small
\begin{tabular}{@{}ll@{}}
\toprule
Layer & Output shape \\
\midrule
RGB input & $3\times64\times64$ \\
Conv $3\to32$; $2\times2$ max pool & $32\times32\times32$ \\
Conv $32\to64$, stride 2 & $64\times16\times16$ \\
Conv $64\to128$, stride 2 & $128\times8\times8$ \\
Conv $128\to192$, stride 2 & $192\times4\times4$ \\
Adaptive average pooling, flatten & $192$ \\
Linear $192\to2048$ & $2048$ \\
\bottomrule
\end{tabular}
\end{table}

\subsection{Dynamics Architecture}
\label{app:dynamics}
Table~\ref{tab:architecture-parameters} summarizes the dynamics networks. Encoder parameter counts are identical across the three methods. Hidden widths are chosen to approximately match total parameter counts across methods, with a maximum difference below $0.024\%$. Every MLP has two hidden layers with $\tanh$ activations and a linear output. LeHami and NWM use scalar MLPs without explicit quadratic or linear shortcuts. The three reserved control channels are zero in this experiment. NWM uses the vector field and splitting update in Eqs.~\eqref{eq:field} and~\eqref{eq:split}.

\begin{table}[!ht]
\centering
\caption{Dynamics architectures. Depth counts hidden layers only; each MLP also has a linear output layer. Width is per hidden layer.}
\label{tab:architecture-parameters}
\small
\setlength{\tabcolsep}{3pt}
\begin{tabular}{@{}lrrr@{}}
\toprule
 & WM & LeHami & NWM \\
\midrule
Number of MLPs & 1 & 2 & 6 \\
State input per MLP & 60 & 30 & 20 \\
Hidden layers per MLP & 2 & 2 & 2 \\
Hidden width & 1501 & 1087 & 625 \\
Output per MLP & 60 & 1 & 1 \\
Integrator & Euler & Leapfrog & Strang \\
\midrule
Dynamics parameters & 2,440,686 & 2,441,432 & 2,441,280 \\
\bottomrule
\end{tabular}
\end{table}

\end{document}